\pdfoutput=1
\documentclass[10pt,twocolumn,letterpaper]{article}

\usepackage[pagenumbers]{cvpr}

\usepackage{colortbl}
\usepackage{tabularx}
\usepackage{microtype}

\ifcsname nolinenumbers\endcsname\else
  \newenvironment{nolinenumbers}{}{}
\fi

\definecolor{cvprblue}{rgb}{0.21,0.49,0.74}
\usepackage[breaklinks,colorlinks,allcolors=cvprblue]{hyperref}

\makeatletter
\newcommand{\extlabel}[2]{\@namedef{r@#1}{{#2}{}{}{}{}}}
\extlabel{sec:appendix_details}{A}
\extlabel{sec:appendix_evaluations}{B}
\extlabel{sec:appendix_ablations}{C}
\extlabel{sec:appendix_qualitative}{D}
\makeatother

\title{Words to Masks: Pixel Grounding by Reading Out Pretrained MLLM Representations}

\author{%
Yejie Guo$^{1*}$ \quad
Haobo Yuan$^{1*}$ \quad
Haotao Wang$^{2}$\\[2pt]
Chung-Chi Tsai$^{2}$ \quad
Lee Hsin-Ying$^{1}$ \quad
Ming-Hsuan Yang$^{1}$\\[5pt]
{\normalsize $^{1}$University of California, Merced \qquad $^{2}$Qualcomm Technologies, Inc.}%
}

\begin{document}
\twocolumn[{
    \begin{@twocolumnfalse}
        \begin{nolinenumbers}
            \vspace{-10pt}
            \maketitle
            \vspace{-14pt}
            \noindent\begin{minipage}{\textwidth}
    \captionsetup{type=figure}
    \centering
    \includegraphics[width=.95\textwidth]{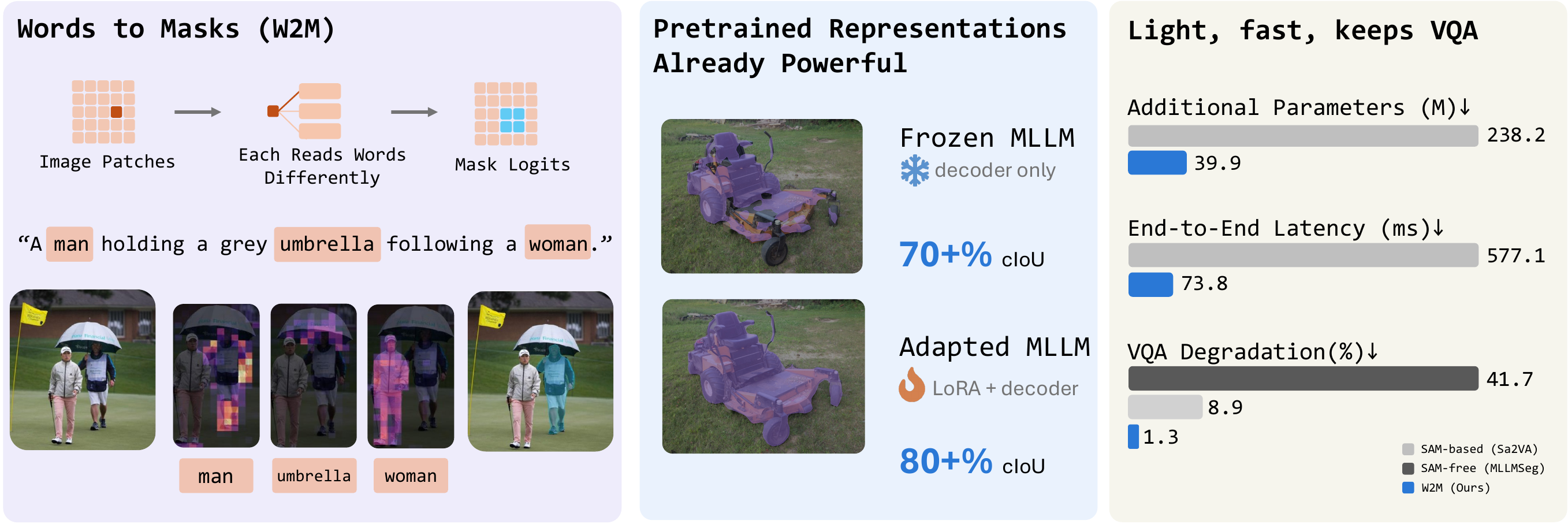}
     \caption{\textbf{Words to Masks.} (Left) Native image patches selectively retrieve object and relational cues from contextualized text states to predict target masks. (Middle) Pretrained readout reaches 70+\% cIoU with a frozen MLLM and 80+\% with adaptation. (Right) W2M-8B cuts added parameters by 83\% and latency by 87\% vs.\ Sa2VA-8B (Table~\ref{tab:res}), with only a 1.3\% average relative VQA drop (Table~\ref{tab:vqa}).}
    \label{fig:teaser}
\end{minipage}
\par\vspace{12pt}

            \vspace{-6pt}
        \end{nolinenumbers}
    \end{@twocolumnfalse}
}]
{\renewcommand\thefootnote{}\footnotetext{$^*$Equal contribution.}}
\begin{abstract}
Pixel-level grounding enables multimodal large language models (MLLMs) to translate visual understanding into precise interactions for AI assistants and embodied agents. However, existing methods rely on costly specialist segmenters or segmentation-specific adaptations, increasing computation and risking degradation of general vision-language capabilities. Our key insight is that pretrained multimodal representations already contain substantial segmentation-relevant information, and the main challenge is accessing it effectively. We introduce Words to Masks (W2M), a lightweight interface where native visual features retrieve target cues from contextualized text states via spatially adaptive cross-attention, without external segmenters, dedicated SEG embeddings, or attention modifications. Remarkably, training only the decoder with a frozen MLLM achieves 70\% cIoU on referring segmentation, rising to 80\% with full adaptation. Controlled experiments confirm that text-state guidance outperforms SEG-state conditioning, while decoding from native visual features better preserves general vision-language capabilities. Across tasks, W2M matches or surpasses specialist-assisted methods with 83\% fewer added parameters and 87\% lower inference latency than a representative SAM-based baseline, highlighting the potential of pretrained representation readout for accurate, efficient segmentation. Code and weights are available at \url{https://github.com/gyj155/W2M}.

\end{abstract}

\section{Introduction}
\label{sec:intro}
Pixel-level visual grounding enables multimodal large language models (MLLMs) to translate visual understanding into precise interactions, supporting applications such as interactive assistants \cite{rasheed2024glamm,wang2024segllm,zhang2024omg,liu2026unipixel,wei2024hyperseg} and embodied agents \cite{huang2023voxposer}. Recent MLLMs \cite{liu2023visual,zhu2025internvl3exploringadvancedtraining,bai2025qwen25vltechnicalreport,peng2024grounding,chen2023shikra,wang2023visionllm} have demonstrated capabilities in visual recognition, instruction following, and multimodal reasoning. However, extending these capabilities to pixel-level segmentation often incurs computational overhead~\cite{wen2026routing,shen2026fast} or requires segmentation-specific architectural adaptations~\cite{zhang2026flowseg}, increasing model complexity and risking degradation of general vision-language capabilities~\cite{lai2024lisa,sa2va,zhang2026rethinking,liu2026better}.

A prominent line of work \cite{lai2024lisa,rasheed2024glamm,xia2024gsva,sa2va,blume2025partonomy,sahoo2026conversational} connects MLLMs to specialist segmenters such as SAM and SAM2 \cite{kirillov2023segment,ravi2025sam}. While effective, these methods introduce substantial parameters, latency, and deployment complexity. Another direction eliminates external segmenters but relies on dedicated SEG embeddings \cite{ren2024pixellm,zhang2026rethinking}, LLM-processed image features \cite{wang2025unlocking,tang2026ufo}, or modified attention mechanisms \cite{ren2024pixellm,wang2025unlocking,tang2026ufo,zhang2026rethinking}. Although specialist-free, these approaches introduce segmentation-specific representations or computational pathways into the MLLM, complicating adaptation and creating competing demands with its original multimodal understanding objectives~\cite{zhang2026rethinking,liu2026better}. This raises a fundamental question: Must MLLMs rely on external segmentation specialists or learn specialized segmentation representations, or can accurate masks be recovered directly from representations they already compute?

Two observations motivate this perspective. First, pretrained MLLMs already exhibit implicit visual grounding~\cite{schaumloffel2026mechanisms}: certain attention heads can identify image regions corresponding to referring expressions without explicit grounding supervision \cite{kang2025your,cao2024emergent}. Moreover, contextualized text states naturally integrate visual evidence and preceding instructions during causal processing, retaining complementary object, attribute, and relational cues across token positions~\cite{corradini2026which} as a readily available source of target-conditioned semantic guidance. Second, vision encoders in pretrained MLLMs \cite{radford2021learning,zhai2023sigmoid} produce contextually enriched, spatially structured patch features \cite{wang2024sclip,zhang2024exploring} before visual token compression and language-model processing, which transfer strongly to downstream dense prediction tasks \cite{oquab2023dinov2,wang2024sclip,zhang2024exploring}. Together, these observations suggest that much of the semantic and spatial information required for segmentation is already accessible in pretrained multimodal representations~\cite{li2026hglmm}. Rather than learning entirely new segmentation-specific representations, the key is to effectively retrieve and spatially align the information they provide~\cite{jiang2025analyzing}.

Motivated by this insight, we introduce Words to Masks (W2M), a lightweight segmentation interface connecting contextualized text states with pre-compression native visual features from the MLLM's vision encoder. Rather than compressing target information into a single dedicated SEG state, W2M exposes variable-length contextualized text representations, allowing different visual locations to selectively retrieve and combine relevant semantic cues through cross-attention. A shared lightweight decoder then predicts masks directly from native visual features, alleviating dense-prediction demands on LLM-processed image states. Preserving the backbone's causal attention and generation process, W2M supports direct segmentation, grounded generation, and multi-round interaction without external specialists or segmentation-specific language-backbone modifications.

Our experiments validate this representation-readout perspective. Training only the lightweight decoder with the pretrained MLLM frozen already achieves $\approx$70\% cIoU on referring expression segmentation (rising to 80\% with full adaptation), showing that substantial spatial information can be recovered without updating the backbone. Controlled studies further confirm that conditioning on contextualized text states outperforms single-state and pooled alternatives, especially on multi-constraint expressions, while decoding from native visual features relieves LLM image states of dense prediction and better preserves general vision-language capabilities. Across diverse grounding tasks, W2M matches or outperforms specialist-assisted and specialist-free methods, reducing additional parameters by 83\% and inference latency by 87\% compared to Sa2VA-8B \cite{sa2va} with only a 1.3\% average relative VQA drop.
Our contributions are threefold:
\begin{itemize}
\item We demonstrate that substantial segmentation-relevant information can be recovered from pretrained MLLM representations, supported by frozen-backbone experiments and controlled representation analyses.
\item We introduce W2M, a lightweight, minimally intrusive interface that enables spatially adaptive semantic retrieval from contextualized text states and dense prediction on native visual features, without external segmenters or modifications to causal computation.
\item We achieve strong grounding segmentation with substantially lower compute overhead while preserving general vision-language capabilities across benchmarks.
\end{itemize}
\section{Related Work}
\label{sec:related_work}

\noindent\textbf{Pretrained Representations for Visual Grounding.}
MLLM vision encoders produce linguistically aligned, spatially structured features~\cite{radford2021learning,zhai2023sigmoid,dosovitskiy2021image,zhu2025internvl3exploringadvancedtraining} that transfer well to dense prediction~\cite{wang2024sclip,zhang2024exploring}, whereas spatial token compression~\cite{zhu2025internvl3exploringadvancedtraining,bai2025qwen25vltechnicalreport,bai2025qwen3,team2025kimi,guo2024llava} and LLM processing~\cite{liu2025visual} sacrifice spatial granularity and fine perceptual cues. While prior work uses emergent cross-modal attention~\cite{kang2025your,cao2024emergent} to guide decoders~\cite{wu2025f,abdelrahman2026segment}, we instead read target semantics directly from contextualized text states and align them with native visual features.

\makeatletter
\AddToHook{cmd/@combinefloats/before}[fig2-spacing]{%
    \let\figtwo@savedelt\@elt
    \def\@elt#1{\ifnum#1=\figtwo@box\relax
        \raggedbottom
        \setlength{\textfloatsep}{10pt}%
        \RemoveFromHook{cmd/@combinefloats/before}[fig2-spacing]%
    \fi}%
    \@toplist
    \let\@elt\figtwo@savedelt
}
\begin{figure}[t]
    \xdef\figtwo@box{\number\@currbox}
    \makeatother
    \centering
    \includegraphics[width=.95\linewidth]{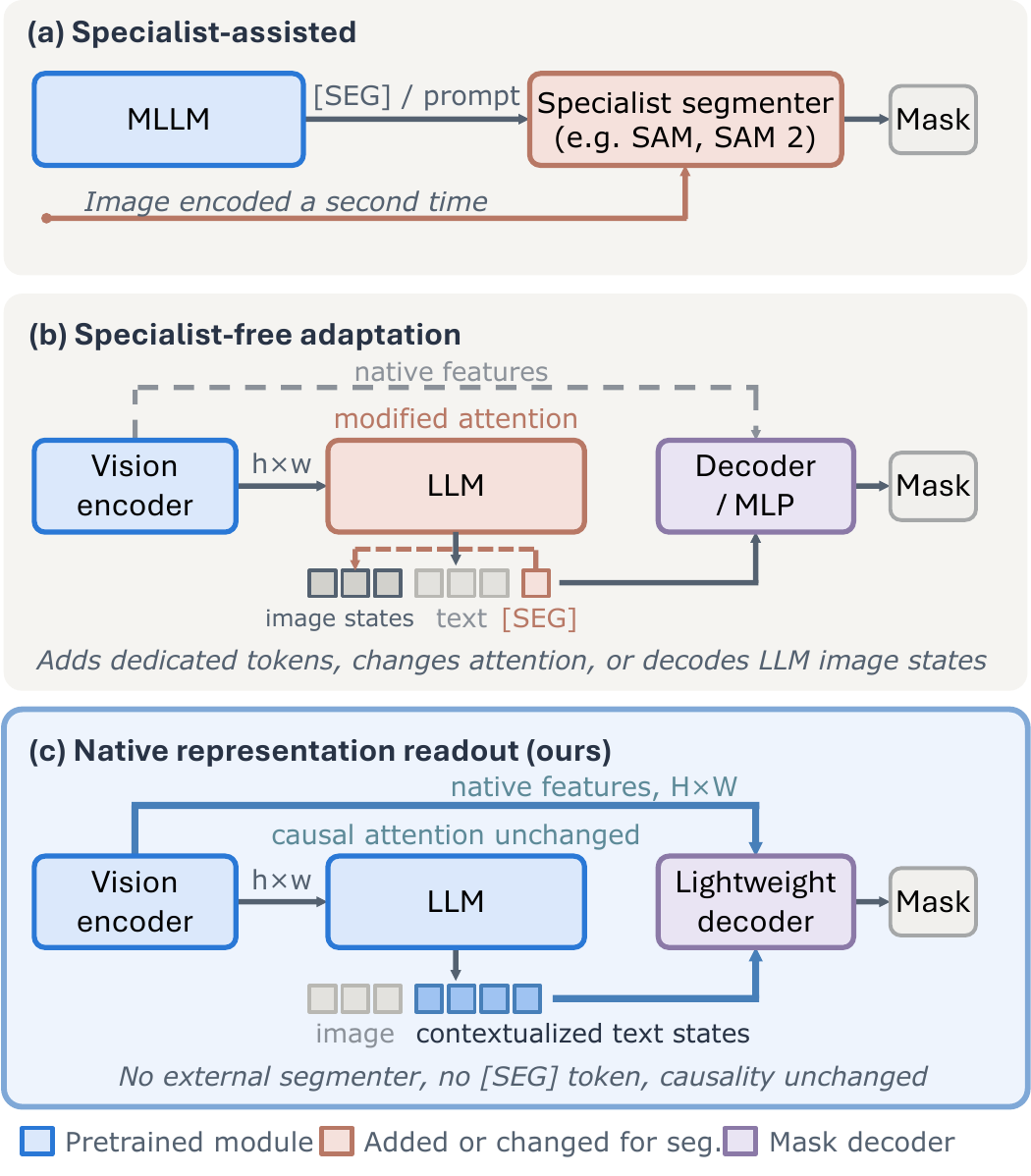}
    \caption{
    \textbf{MLLM segmentation interfaces.} Unlike (a) specialist-assisted~\cite{lai2024lisa,sa2va} and (b) specialist-free adaptations~\cite{ren2024pixellm,wang2025unlocking,zhang2026rethinking}, (c) our native representation readout connects contextualized text states with native visual features while leaving backbone causal computation unchanged.}
    
    \label{fig:segmentation_interfaces}
\end{figure}
\makeatother

\noindent\textbf{Specialist-Assisted Segmentation.}
Many methods pair MLLMs with external segmenters like SAM, SAM2, or Mask2Former~\cite{kirillov2023segment,ravi2025sam,mask2former} via learned embeddings, prompts, proposals~\cite{lai2024lisa,xia2024gsva,rasheed2024glamm,sa2va,chen2024sam4mllm,zhang2024groundhog,wei2025instructseg,qian2025reasoning,cao2025refer}, or frozen attention and mask-codebook tokens~\cite{wu2025f,zhou2026samtok}. However, external specialists incur two drawbacks: (1) MLLM-SAM hybrids re-encode the image, adding parameters and latency~\cite{lai2024lisa,rasheed2024glamm,sa2va}; and (2) compressing semantics into prompts or compact tokens restricts fine-grained attributes and relational cues~\cite{lai2024lisa,rasheed2024glamm,zhou2026samtok}.

\noindent\textbf{Specialist-Free Segmentation.}
Inspired by earlier word-to-pixel segmenters~\cite{yang2022lavt,wang2022cris,ding2021vision,li2021referring,chng2024mask,xiao2024oneref,dai2025deris}, recent specialist-free MLLMs (Fig.~\ref{fig:segmentation_interfaces}b) either add dedicated mask or patch-reference tokens~\cite{ren2024pixellm,wang2025himtok,lan2025text4seg,li2026densemllm,su2026patch}, or modify attention and decode from LLM visual states~\cite{tang2026ufo,zhang2026rethinking,wang2025unlocking}. Even methods incorporating vision-encoder features remain complex or tightly coupled: PixelLM~\cite{ren2024pixellm} relies on multi-scale codebooks and heavy multi-layer fusion with high latency, while MLLMSeg~\cite{wang2025unlocking} still fuses LLM-processed visual states conditioned on a single \texttt{[SEG]} token. Crucially, repurposing LLM visual states for dense prediction introduces competing demands that degrade VQA and reasoning~\cite{wu2025f,sa2va,zhang2026rethinking,liu2026better}, which parallel schemes like STAMP~\cite{liu2026better} also aim to mitigate.

W2M (Fig.~\ref{fig:segmentation_interfaces}c) connects variable-length contextualized text states directly to pre-compression vision-encoder features through spatially adaptive cross-attention, preserving general vision-language capabilities without external specialists, dedicated tokens, attention changes, or dense-prediction demands on LLM visual states.

\begin{figure*}[t]
\centering
    \begin{nolinenumbers}
        \noindent\begin{minipage}{.95\textwidth}
            \captionsetup{type=figure}
            \centering
            \includegraphics[width=\textwidth]{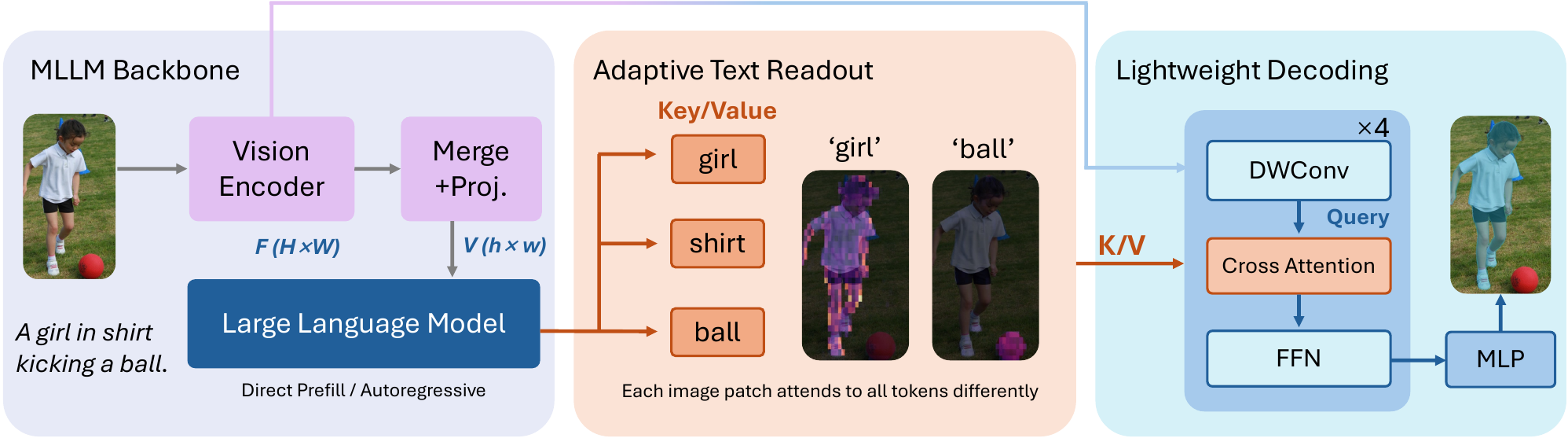}
            \caption{\textbf{Overview of W2M with real cross-attention visualizations.} \textbf{(Left)} Native pre-merge visual features $F(H\times W)$ are extracted before token compression $V(h\times w)$, while the LLM computes contextualized text states. \textbf{(Middle)} In Adaptive Text Readout, visual patches query variable-length text tokens (\texttt{Key/Value}); the computed attention maps show patches selectively attending to `girl' and `ball'. \textbf{(Right)} Through four blocks of local spatial mixing, Cross-Attention, and FFN refinement, the decoder integrates retrieved object and relational cues to produce masks.}
            \label{fig:method}
        \end{minipage}
    \end{nolinenumbers}
\end{figure*}
\section{Method}
\label{sec:method}

\subsection{Representation Readout}
\label{sec:method_overview}

We aim to translate pretrained MLLMs' visual understanding into accurate pixel-level segmentation while preserving general vision-language capabilities and efficiency. Pretrained MLLMs already compute complementary semantic and spatial representations~\cite{liu2025visual,corradini2026which}. Rather than introducing segmentation-specific representations into the language backbone \cite{lai2024lisa,ren2024pixellm,tang2026ufo,lu2026coprs,zhang2024psalm}, we investigate how to effectively read out and align these representations.

\noindent \textbf{Complementary representations.}
For image $I$, the pretrained vision encoder produces spatially structured features
\begin{equation}
    F = E_v(I) \in \mathbb{R}^{H \times W \times d_v}.
\end{equation}
The visual adapter merges and projects these features into visual embeddings $V \in \mathbb{R}^{h \times w \times d_l}$, where $h < H$ and $w < W$, before passing them to the causal language model~\cite{zhu2025internvl3exploringadvancedtraining}. Contextualized text states integrate preceding visual and linguistic context, including referring instructions inaccessible to earlier image-token states under causal attention~\cite{wen2026exploring}. They provide target-conditioned semantics, while native visual features retain spatial structure for dense prediction.

\noindent \textbf{Segmentation formulation.}
Let $T_S = \{t_i\}_{i \in S}$ denote selected final-layer text hidden states, where $S$ specifies positions associated with a segmentation request or generated target phrase. We formulate mask prediction as
\begin{equation}
    \hat{M}_S = D_\phi(F, T_S),
    \label{eq:readout}
\end{equation}
where $D_\phi$ is a shared lightweight decoder. W2M directly connects contextualized target semantics with native spatial features, enabling segmentation through a target-conditioned readout while preserving the MLLM's causal attention and autoregressive generation.

\subsection{Adaptive Text Readout}
\label{sec:text_readout}

\noindent \textbf{Contextualized text guidance.}
Referring expressions identify targets through complementary cues, including object identity, appearance, attributes, and spatial relationships~\cite{yu2016modeling,yu2018mattnet,yu2025latent,hu2025groundingsuite}. SEG-based interfaces typically aggregate target information into a dedicated hidden state \cite{lai2024lisa,xia2024gsva,rasheed2024glamm,ren2024pixellm,li2025lira}. Although such a state can encode preceding context, single-state conditioning prevents direct selection among linguistic cues distributed across the description.

W2M instead exposes variable-length contextualized text states, allowing spatial locations to access and combine semantic cues according to their visual content.

\noindent \textbf{Spatially adaptive cross-attention.}
We map native visual features and selected text states to a shared dimension $d$:
\begin{equation}
    X^{(0)} = P_v(F) \in \mathbb{R}^{HW \times d},
    \quad
    Z = P_t(T_S) \in \mathbb{R}^{|S| \times d},
\end{equation}
where $P_v$ and $P_t$ each consist of layer normalization~\cite{ba2016layer} followed by a linear projection.

W2M uses visual features as queries and contextualized text states as keys and values~\cite{yang2022lavt}. We use scaled dot-product attention~\cite{vaswani2017attention}. For a single attention head,
\begin{equation}
\begin{gathered}
    Q = XW_q, \quad K = ZW_k, \quad V_t = ZW_v,\\
    \mathcal{A}(X,Z)
    = \operatorname{softmax}
    \left(\frac{QK^\top}{\sqrt{d_k}}\right)V_t.
\end{gathered}
\label{eq:text_readout}
\end{equation}
The retrieved representation at spatial location $p$ is
\begin{equation}
    r_p = \sum_{i \in S} \alpha_{p,i} W_v z_i,
    \qquad
    \alpha_{p,i} =
    \operatorname{softmax}_{i \in S}
    \left(\frac{q_p^\top k_i}{\sqrt{d_k}}\right).
\end{equation}

This allows different image regions to adaptively combine relevant semantic cues according to their visual content. For example, visually similar objects may be distinguished through different combinations of appearance attributes and relational information. In contrast, single-state cross-attention provides the same semantic value to every spatial query, leaving spatial differentiation to subsequent visual processing. Multiple contextualized states enable spatially selective semantic retrieval without compressing the description into a dedicated SEG embedding.

These states come from the MLLM's ordinary causal computation, requiring neither a separate language encoder nor explicit word-to-pixel alignment labels beyond the task-level mask supervision. The additional computational overhead over single-state conditioning is small (see Appendix Sec.~\ref{sec:appendix_ablations}). Controlled comparisons in Sec.~\ref{sec:exp_text} validate this design.

\subsection{Native Visual Decoding}
\label{sec:visual_decoding}

\noindent \textbf{Native visual features.}
While text states provide target semantics, mask prediction requires spatially structured visual information. Unlike approaches using LLM-processed image states for spatial prediction \cite{wang2025unlocking,tang2026ufo,zhang2026rethinking}, W2M directly decodes from the vision encoder's pre-merge feature grid $F$. This preserves patch-level spatial structure before token compression and shifts target-dependent spatial refinement into the decoder, reducing dense-prediction demands on LLM-processed image states. Sec.~\ref{sec:exp_visual} shows that alleviating this competing optimization burden improves the segmentation--language trade-off.

\noindent \textbf{Lightweight mask decoder.}
The decoder contains four blocks combining local spatial mixing, text-conditioned cross-attention, and feature transformation. Starting from $X^{(0)}$, each block performs
\begin{equation}
\begin{aligned}
    \widetilde{X}^{(\ell)}
    &= X^{(\ell-1)}
    + \operatorname{Local}(X^{(\ell-1)}),\\
    \overline{X}^{(\ell)}
    &= \widetilde{X}^{(\ell)}
    + \operatorname{CrossAttn}(\widetilde{X}^{(\ell)}, Z),\\
    X^{(\ell)}
    &= \overline{X}^{(\ell)}
    + \operatorname{FFN}(\overline{X}^{(\ell)}).
\end{aligned}
\label{eq:decoder}
\end{equation}
All sublayers use pre-normalization. Local mixing employs a $3\times3$ depthwise convolution, while cross-attention implements the multi-head version of Eq.~\ref{eq:text_readout}. Across blocks, visual features are progressively refined while the projected text condition $Z$ remains shared.

A position-wise mask head produces foreground logits:
\begin{equation}
    L_S =
    \operatorname{MLP}_{\mathrm{mask}}
    \left(\operatorname{LN}(X^{(4)})\right)
    \in \mathbb{R}^{HW \times 1}.
\end{equation}
The logits are reshaped to the native $H \times W$ grid and bilinearly upsampled to the target mask resolution, using a hidden dimension of $d = 1024$. For mainstream MLLMs such as InternVL3~\cite{zhu2025internvl3exploringadvancedtraining} and Qwen2.5-VL~\cite{bai2025qwen25vltechnicalreport}, this corresponds to a $32 \times 32$ grid (versus $16 \times 16$ after token merging). Even at $32 \times 32$, simple bilinear interpolation already achieves strong mask quality without noticeable blocky artifacts. Without extra high-resolution priors, replacing interpolation with transposed convolutions or MLP upsamplers yields negligible gains while adding parameters and latency (Appendix Sec.~\ref{sec:appendix_ablations}, alongside boundary and scale analyses); we thus retain bilinear upsampling and leave image-guided refinement to future work.

Unlike approaches modifying backbone attention to enable additional visual or segmentation-token interactions \cite{tang2026ufo,zhang2026rethinking}, W2M performs target-conditioned spatial interactions within the lightweight decoder, leaving causal attention unchanged. Sec.~\ref{sec:exp_main} reports computational benefits.

\subsection{Inference and Training}
\label{sec:inference_training}

\noindent\textbf{Direct segmentation.}
When a request can be resolved directly from the instruction, or minimum latency is preferred, W2M predicts a mask in a single prefill pass without token generation. The set $S$ includes all valid non-image tokens in the single-turn input sequence (excluding \texttt{<IMG\_CONTEXT>} tokens, with no system prompt or dialogue history). The decoder predicts from $F$ and $T_S$, bilinearly upsamples the logits to the original image resolution, and binarizes them at $\text{logit} > 0$.

\noindent\textbf{Grounded generation.}
When language generation is required, W2M extracts target states from generated responses, where target phrases are delimited by \texttt{<p>} and \texttt{</p>} following~\cite{rasheed2024glamm,sa2va}. Each $S_j$ contains strictly the token positions inside the $j$-th marker pair, excluding the delimiters:
\begin{equation}
\hat{M}_j = D_\phi(F, T_{S_j}), \quad j = 1, \dots, N.
\end{equation}
Visual features $F$ are computed once and reused across targets. Crucially, GCG outputs one mask per phrase ($N \ge 1$), whereas GRES (evaluated in generative mode) maps an entire query to a single \texttt{<p>...</p>} span whose decoded mask directly predicts the union over all matching instances without post-hoc mask merging.

\noindent\textbf{Multi-round and no-target grounding.}
For multi-round grounding~\cite{wang2024segllm}, W2M retains prior user queries, generated model responses, and text region reference IDs as text history, without feeding back prior predicted masks or overlays. Across turns, visual features $F$ can be directly reused while $S$ reads only the current phrase states conditioned on the accumulated dialogue via causal attention. For absent targets in GRES, W2M generates ``\texttt{No matching object for <p>expression</p>.}'' with all-zero mask supervision. Under the same inner-span rule, $S$ still selects only the tokens inside \texttt{<p>...</p>}, conditioned by the preceding negative prefix through causal attention. N-acc is scored from this generated negative prefix, avoiding a dedicated rejection token as in GSVA~\cite{xia2024gsva}.

\noindent\textbf{Joint training.}
We jointly supervise language modeling and mask prediction using BCE and Dice losses~\cite{milletari2016v}:
\begin{equation}
\mathcal{L} = \mathcal{L}_{\text{text}} + \mathcal{L}_{\text{mask}},
\end{equation}
\begin{equation}
\mathcal{L}_{\text{mask}} = \lambda_{\text{BCE}}\mathcal{L}_{\text{BCE}} + \lambda_{\text{Dice}}\mathcal{L}_{\text{Dice}},
\end{equation}
where $\mathcal{L}_{\text{text}}$ is next-token cross-entropy over supervised assistant responses, and we set $\lambda_{\text{BCE}} = 2$ and $\lambda_{\text{Dice}} = 0.5$ following LISA and GLaMM~\cite{lai2024lisa,rasheed2024glamm}. Direct segmentation without response generation uses $\mathcal{L}_{\text{mask}}$ alone.

To improve boundary accuracy with $32 \times 32$ predictions, we design a mixed-region balanced BCE loss using a $16 \times 16$ reference grid. Grid cells containing both valid foreground and background pixels are marked as mixed boundary cells, and single-class cells as pure homogeneous cells. We separately average pixel-wise BCE over all valid pixels within mixed cells and within pure cells, then equally average the two region-set losses. During training, $32 \times 32$ logits are bilinearly upsampled to the ground-truth mask resolution to supervise both mixed-region BCE and valid-pixel Dice losses. In our ablation (Appendix Sec.~\ref{sec:appendix_ablations}), this formulation improves cIoU by 1.1 points and Boundary IoU~\cite{cheng2021boundary} by 3.3 points over standard BCE (full details in Appendix Sec.~\ref{sec:appendix_details}).

All tasks share the decoder and mask objective. Sec.~\ref{sec:exp_frozen} evaluates frozen-backbone readout and joint adaptation.

\raggedbottom

\section{Experiments}
\label{sec:experiments}

The Appendix covers implementation, losses, and protocols (Sec.~\ref{sec:appendix_details}); generative results, latency breakdowns, and additional benchmark evaluations (Sec.~\ref{sec:appendix_evaluations}); ablations and overhead (Sec.~\ref{sec:appendix_ablations}); and qualitative results (Sec.~\ref{sec:appendix_qualitative}).

\begin{table*}[t]
    \begin{nolinenumbers}
    
\noindent\begin{minipage}{\textwidth}
\centering
\captionsetup{type=table,hypcap=false,font=footnotesize,skip=3pt}
\footnotesize
\setlength{\tabcolsep}{2pt}
\renewcommand{\arraystretch}{0.90}
\caption{
Referring expression segmentation on RefCOCO, RefCOCO+, and RefCOCOg (cIoU, \%).
Extra denotes additional parameters beyond the pretrained MLLM.
Latency is measured on a single RTX A6000 over validation samples at $448\times448$ resolution, without image tiling.
}
\label{tab:res_comparison}
\label{tab:res}
\scriptsize
\begin{tabularx}{\linewidth}{>{\raggedright\arraybackslash}p{0.16\linewidth}c*{10}{>{\centering\arraybackslash}X}}
\toprule
\textbf{Method} & \textbf{w/ Specialist} & \textbf{Extra} & \textbf{Latency} & \multicolumn{3}{c}{\textbf{RefCOCO}} & \multicolumn{3}{c}{\textbf{RefCOCO+}} & \multicolumn{2}{c}{\textbf{RefCOCOg}} \\
\cmidrule(lr){5-7}\cmidrule(lr){8-10}\cmidrule(lr){11-12}
 &  & \textbf{(M)} & \textbf{(ms)} & \textbf{val} & \textbf{testA} & \textbf{testB} & \textbf{val} & \textbf{testA} & \textbf{testB} & \textbf{val} & \textbf{test} \\
\midrule

LISA-7B \cite{lai2024lisa}  & $\checkmark$ & 658.9 & 707.7 & 74.1 &76.5 &71.1 & 62.4 &67.4& 56.5 &66.4 &68.5 \\
GSVA-7B \cite{xia2024gsva}  & $\checkmark$ & 658.9 & 1043.5 & 76.4 &77.4 &72.8 &64.5 &67.7 &58.6 &71.1 &72.0 \\
GLaMM \cite{rasheed2024glamm}& $\checkmark$ & 958.1 & 807.2 & 79.5 & 83.2 & 76.9 & 72.6 & 78.7 & 64.6 & 74.2 & 74.9 \\
UniPixel-3B \cite{liu2026unipixel} & $\checkmark$ & 127.1 & 240.3 & 81.9 & 83.5 & 78.6 & 75.3 & 80.3 & 70.6 & 77.2 & 78.5 \\
SAMTok-3B \cite{zhou2026samtok}& $\checkmark$ & 227.9 & 647.6 & \underline{82.4} & 83.9 & \underline{79.9} & \underline{78.4} & \underline{81.8} & \textbf{74.8} & 79.0 & 79.1 \\
OMG-LLaVA \cite{zhang2024omg}& $\checkmark$ &  85.0 & 468.4 & 75.6 &77.7 &71.2 &65.6 &69.7 &58.9 &70.7 &70.2 \\

Sa2VA-2B \cite{sa2va} & $\checkmark$ & 227.2 & 294.4 & 81.9 & \underline{84.7} & 77.5 & 76.3 & 81.2 & 71.7 & \underline{80.4} & \underline{81.1} \\
Sa2VA-8B \cite{sa2va}& $\checkmark$ & 238.2 & 577.1 & \textbf{84.9} & \textbf{85.9} & \textbf{80.9} & \textbf{79.4} & \textbf{82.8} & \underline{74.7} & \textbf{83.3} & \textbf{83.5} \\

\midrule

VistaLLM-7B \cite{pramanick2024jack} & $\times$ & --  & -- & 74.5 &76.0 &72.7 &69.1 &73.7 &64.0 &69.0 &70.9 \\
HiMTok-8B \cite{wang2025himtok} & $\times$ &  644.3 & 791.8 & 81.1 & 81.2 & 79.2 & 77.1 & 78.8 & 71.5 & 75.8 & 76.7 \\
Text4Seg \cite{lan2025text4seg} & $\times$  & 0.0 & 6232.4 & 74.7 &77.4 &71.6 &68.5 &73.6 &62.9 &70.7 &71.6 \\
PixelLM-7B \cite{ren2024pixellm}& $\times$ & 69.0 & 1020.7 & 73.0 & 76.5 & 68.2 & 66.3 & 71.7 & 58.3 & 69.3 & 70.5 \\
UFO-8B \cite{tang2026ufo}& $\times$ & 0.0 & 792.1 & 80.0 & 81.6 & 78.1 & 76.7 & 79.9 & 72.3 & 75.5 & 76.3 \\
MLLMSeg-8B \cite{wang2025unlocking}& $\times$ &  34.4 & 70.8 & 81.0& 82.4& 78.7 & 76.4 &79.1 & 72.5 & \underline{79.9} &\textbf{80.8} \\
SELF1E-8B \cite{zhang2026rethinking}& $\times$ & 154.2 & 75.7 & \underline{82.5} & \underline{83.8} & \underline{80.1} & \textbf{77.6} & \underline{81.6} & \textbf{73.7} & 79.1 & 79.8 \\

\midrule
\rowcolor[RGB]{232,243,252}
\textbf{W2M-2B} & $\times$ & 37.9 & 56.5 & 81.2 & 82.7 & 78.6 & 74.2 & 79.0 & 69.6 & 77.7 & 78.6 \\

\rowcolor[RGB]{232,243,252}
\textbf{W2M-8B} & $\times$ & 39.9 & 73.8 & \textbf{82.8} & \textbf{84.2} & \textbf{80.6} & \underline{77.3} & \textbf{81.7} & \underline{72.6} & \textbf{80.0} & \underline{80.5} \\
\bottomrule
\end{tabularx}
\end{minipage}
\par

    \vspace{5pt}
    \noindent\begin{minipage}{\textwidth}
        \begin{minipage}[b]{\dimexpr(\textwidth-\columnsep)/2\relax}
            
\noindent\begin{minipage}[b]{\linewidth}
\centering
\captionsetup{type=table,hypcap=false,font=footnotesize,skip=3pt}
\footnotesize
\setlength{\tabcolsep}{0.5pt}
\renewcommand{\arraystretch}{1.0}
\caption{
Vision-language capabilities after segmentation adaptation. Avg.~$\Delta$ is the mean relative change from backbone.
}
\label{tab:vqa_comparison}
\label{tab:vqa}
\footnotesize
\begin{tabularx}{\linewidth}{@{}>{\scriptsize}l*{6}{>{\centering\arraybackslash}X}@{}}
\toprule
\textbf{Method} & {\fontsize{6}{7}\selectfont\textbf{SEED}} & {\fontsize{6}{7}\selectfont\textbf{MMStar}} & \makebox[\linewidth][c]{\fontsize{6}{7}\selectfont\textbf{MMBench}} & {\fontsize{6}{7}\selectfont\textbf{MMMU}} & {\fontsize{6}{7}\selectfont\textbf{AI2D}} & {\fontsize{6}{7}\selectfont\mbox{\textbf{Avg.}\,$\boldsymbol{\Delta}$}}
\\
\midrule

\mbox{InternVL2.5-8B\textsubscript{backbone} \cite{chen2024expanding}} & 76.8 & 60.9 & 85.2 & 51.4 & 84.4 & -- \\
\mbox{InternVL3-2B\textsubscript{backbone} \cite{zhu2025internvl3exploringadvancedtraining}} & 75.6 & 59.9 & 76.7 & 47.0 & 78.6 & -- \\
\mbox{InternVL3-8B\textsubscript{backbone} \cite{zhu2025internvl3exploringadvancedtraining}}& 78.5 & 66.9 & 84.8 & 56.9 & 83.3 & --
\\
\midrule
\mbox{Sa2VA\textsubscript{InternVL2.5-8B} \cite{sa2va}}& 72.6 & 52.7 & 76.8 & 44.7 & 82.1 & $-8.9$ \\
\mbox{MLLMSeg\textsubscript{InternVL2.5-8B} \cite{wang2025unlocking}}& 34.1 & 32.5 & 54.1 & 39.1 & 45.6 & $-41.7$ \\
\mbox{SELF1E\textsubscript{InternVL3-2B} \cite{zhang2026rethinking}}& 73.9 & 52.7 & 68.9 & 42.7 & 73.5 & $-8.0$ \\

\mbox{SELF1E\textsubscript{InternVL3-8B} \cite{zhang2026rethinking}}& 68.7 & 53.6 & 67.0 & 47.6 & 75.8 & $-15.7$
\\
\midrule
\rowcolor[RGB]{232,243,252}
\mbox{\textbf{W2M\textsubscript{InternVL3-2B}}} & 73.0 & 56.3 & 78.2 & 45.7 & 77.1 & $\mathbf{-2.4}$
\\
\rowcolor[RGB]{232,243,252}
\mbox{\textbf{W2M\textsubscript{InternVL3-8B}}}  &\textbf{75.6} & \textbf{65.7} & \textbf{84.1} & \textbf{56.0} & \textbf{84.4} & $\mathbf{-1.3}$
\\
\bottomrule
\end{tabularx}
\par\vspace{0pt}
\end{minipage}
\par

        \end{minipage}\hfill
        \begin{minipage}[b]{\dimexpr(\textwidth-\columnsep)/2\relax}
            \noindent\begin{minipage}[b]{\linewidth}
\centering
\captionsetup{type=table,hypcap=false,font=footnotesize,skip=3pt}
\footnotesize
\setlength{\tabcolsep}{0.75pt}
\renewcommand{\arraystretch}{0.90}
\caption{
Grounded conversation generation on the test split.
We report language-generation quality\cite{banerjee2005meteor, vedantam2015cider} and mask-grounding metrics~\cite{rasheed2024glamm}. (ft) denotes additional GCG fine-tuning after mixed-task training.
}
\label{tab:gcg_comparison}
\label{tab:gcg}
\footnotesize
\begin{tabularx}{\linewidth}{@{}>{\scriptsize}l*{5}{>{\centering\arraybackslash}X}@{}}
\toprule
\textbf{Method} & {\scriptsize\textbf{METEOR}} & {\scriptsize\textbf{CIDEr}} & {\scriptsize\textbf{AP50}} & {\scriptsize\textbf{mIoU}} & {\scriptsize\textbf{Recall}} \\
\midrule
LISA-7B \cite{lai2024lisa}& 12.9 & 32.2 & 24.8 & 61.7 & 35.5 \\
GLaMM-7B \cite{rasheed2024glamm}& 15.8 & 43.5 & 29.2 & 65.6 & 40.8 \\
Sa2VA-8B \cite{sa2va}& 16.2 & 49.0 & 32.2 & \underline{66.8} & 44.5 \\
OMG-LLaVA-7B (ft) \cite{zhang2024omg}& 14.5 & 38.5 & 28.6 & 64.7 & -- \\
SAMTok-7B (ft) \cite{zhou2026samtok}& \textbf{17.4} & \textbf{53.7} & \textbf{37.5} & \textbf{71.2} & \textbf{48.7} \\

\midrule
\rowcolor[RGB]{232,243,252}
\textbf{W2M-2B} & 15.1 & 44.8 & 30.0 & 63.7 & 42.8 \\
\rowcolor[RGB]{232,243,252}
\textbf{W2M-8B} & 16.1 & 47.7 & 31.5 & 65.8 & 45.4 \\
\rowcolor[RGB]{232,243,252}
\textbf{W2M-2B (ft)} & 15.6 & 47.4 & 30.9 & 64.6 & 44.4 \\
\rowcolor[RGB]{232,243,252}
\textbf{W2M-8B (ft)} & \underline{16.3} & \underline{49.6} & \underline{33.5} & 66.4 & \underline{46.3} \\
\bottomrule
\end{tabularx}
\par\vspace{0pt}
\end{minipage}
\par

        \end{minipage}
    \end{minipage}\par
    \end{nolinenumbers}
\end{table*}
\newsavebox{\wTwoMLeftResultsBox}
\newsavebox{\wTwoMReadoutTableBox}
\newsavebox{\wTwoMVisCaptionBox}
\newlength{\wTwoMResultsHeight}
\setcounter{dbltopnumber}{1}
\setcounter{topnumber}{1}
\begin{table}[t]
    \centering
    \begin{nolinenumbers}
    \sbox{\wTwoMLeftResultsBox}{%
    \begin{minipage}[t]{\columnwidth}
        \vspace{0pt}
        
\noindent\begin{minipage}[t]{\linewidth}
\centering
\captionsetup{type=table,hypcap=false,font=footnotesize,skip=3pt}
\footnotesize
\setlength{\tabcolsep}{1pt}
\renewcommand{\arraystretch}{1.35}
\caption{
Generalized referring expression segmentation on gRefCOCO.
We report gIoU, cIoU, and no-target accuracy (N-acc, \%).
(ft) denotes additional GRES fine-tuning after mixed-task training.
}
\label{tab:gres_comparison}
\label{tab:gres}
\scriptsize
\resizebox{\linewidth}{!}{%
\begin{tabular}{@{}l*{9}{c}@{}}
\toprule
\textbf{Method} & \multicolumn{3}{c}{\textbf{Validation}} & \multicolumn{3}{c}{\textbf{testA}} & \multicolumn{3}{c}{\textbf{testB}} \\[-1.5pt]
\cmidrule(lr){2-4}\cmidrule(lr){5-7}\cmidrule(lr){8-10}
\noalign{\vskip -1.5pt}
 & \textbf{gIoU} & \textbf{cIoU} & \textbf{N-acc} & \textbf{gIoU} & \textbf{cIoU} & \textbf{N-acc} & \textbf{gIoU} & \textbf{cIoU} & \textbf{N-acc} \\[-1pt]
\midrule
LISA-7B \cite{lai2024lisa} & 61.6 & 61.8 & 54.7 & 66.3 & 68.5 & 50.0 & 58.8 & 60.6 & 51.9 \\

MLLMSeg-8B \cite{wang2025unlocking}& 75.1 & 71.6 & 73.2 & 77.0 & 76.9 & 72.4 & 69.7 & 68.5 & 65.5 \\
ARGenSeg-8B \cite{wang2026argenseg}& 74.7 & 72.2 & -- & 73.7 & 73.6 & -- & 72.4 & 70.4 & -- \\
GSVA(ft) \cite{xia2024gsva}& 66.5 & 63.3 & 62.4 & 71.1 & 69.9 & 65.3 & 62.2 & 60.5 & 60.6 \\
SAMTok-7B (ft) \cite{zhou2026samtok}& 78.0 & 72.1 & 79.5 & 78.5 & 77.3 & 75.9 & 69.6 & 67.7 & 68.6 \\

\midrule
\rowcolor[RGB]{232,243,252}
\textbf{W2M-2B} & 76.8 & 70.5 & 73.3 & 77.7 & 77.4 & 68.9 & 71.9 & 71.8 & 66.1 \\
\rowcolor[RGB]{232,243,252}
\textbf{W2M-8B} & 78.8 & 72.4 & 75.8 & 79.3 & \underline{79.2} & 72.3 & 73.1 & 72.7 & 67.3 \\
\rowcolor[RGB]{232,243,252}
\textbf{W2M-2B (ft)} & \underline{84.5} & \underline{76.2} & \underline{85.6} & \underline{79.8} & 78.8 & \underline{81.1} & \underline{74.4} & \underline{73.6} & \underline{77.0} \\
\rowcolor[RGB]{232,243,252}
\textbf{W2M-8B (ft)} & \textbf{85.8} & \textbf{77.4} & \textbf{87.5} & \textbf{81.6} & \textbf{80.6} & \textbf{85.4} & \textbf{75.3} & \textbf{74.3} & \textbf{77.9} \\
\bottomrule
\end{tabular}%
}
\end{minipage}
\par

        \par\vspace{8pt}
        \centering
        \captionsetup{type=figure,hypcap=false,font=footnotesize,skip=7pt}
        \includegraphics[width=\linewidth]{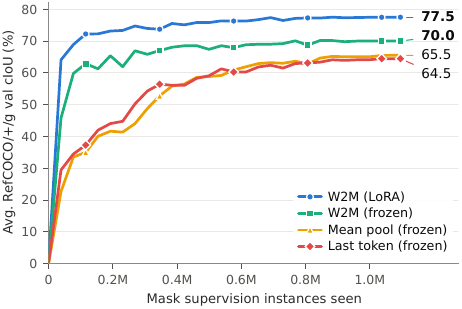}
        \caption{\textbf{Frozen-backbone readout.} }
        \label{fig:frozen}
    \end{minipage}%
    }
    \global\wTwoMResultsHeight=\dimexpr\ht\wTwoMLeftResultsBox+\dp\wTwoMLeftResultsBox\relax
    \usebox{\wTwoMLeftResultsBox}
    \end{nolinenumbers}
\end{table}
\begin{table}[t]
    \centering
    \begin{nolinenumbers}
    \sbox{\wTwoMReadoutTableBox}{%
        \begin{minipage}{\columnwidth}
            \noindent\begin{minipage}{\columnwidth}
\centering
\captionsetup{type=table,hypcap=false,font=footnotesize,skip=5pt,position=top}
\footnotesize
\setlength{\tabcolsep}{4.5pt}
\renewcommand{\arraystretch}{1.0}
\caption{\textbf{Text-state readout ablation.} Mean cIoU (\%) on the full RefCOCO/+/g validation splits and selected subsets.}
\label{tab:text_state_ablation}
\footnotesize
\begin{tabular}{l*{4}{c}}
\toprule
\textbf{Readout} & \textbf{Overall} & \textbf{Attribute} & \shortstack{\textbf{Sin.}\\\textbf{Rela.}} & \shortstack{\textbf{Mult.}\\\textbf{Cons.}} \\
\midrule
Mean pooling & 76.6 & 84.3 & 64.6 & 79.0 \\
SEG Token & 77.0 & 84.2 & \textbf{67.1} & 74.6 \\
SEG Token (FiLM\cite{perez2018film}) & 77.3 & 84.4 & 66.8 & 75.5 \\
Query-indep.\ attn. & 77.2 & 84.4 & 65.2 & 77.8 \\
\rowcolor[RGB]{232,243,252}
All text states & \textbf{78.2} & \textbf{84.7} & 66.0 & \textbf{79.3} \\
\bottomrule
\end{tabular}
\end{minipage}
\par

        \end{minipage}%
    }
    \sbox{\wTwoMVisCaptionBox}{%
        \begin{minipage}{\columnwidth}
            \captionsetup{type=figure,hypcap=false,font=footnotesize,skip=3pt}
            \caption{\textbf{Qualitative comparison and task versatility.}}
            \label{fig:qualitative}
        \end{minipage}%
    }
    \begin{minipage}[t][\wTwoMResultsHeight][b]{\columnwidth}
        \vspace{0pt}
        \centering
        \includegraphics[width=\linewidth,trim=5bp 0 5bp 0,clip]{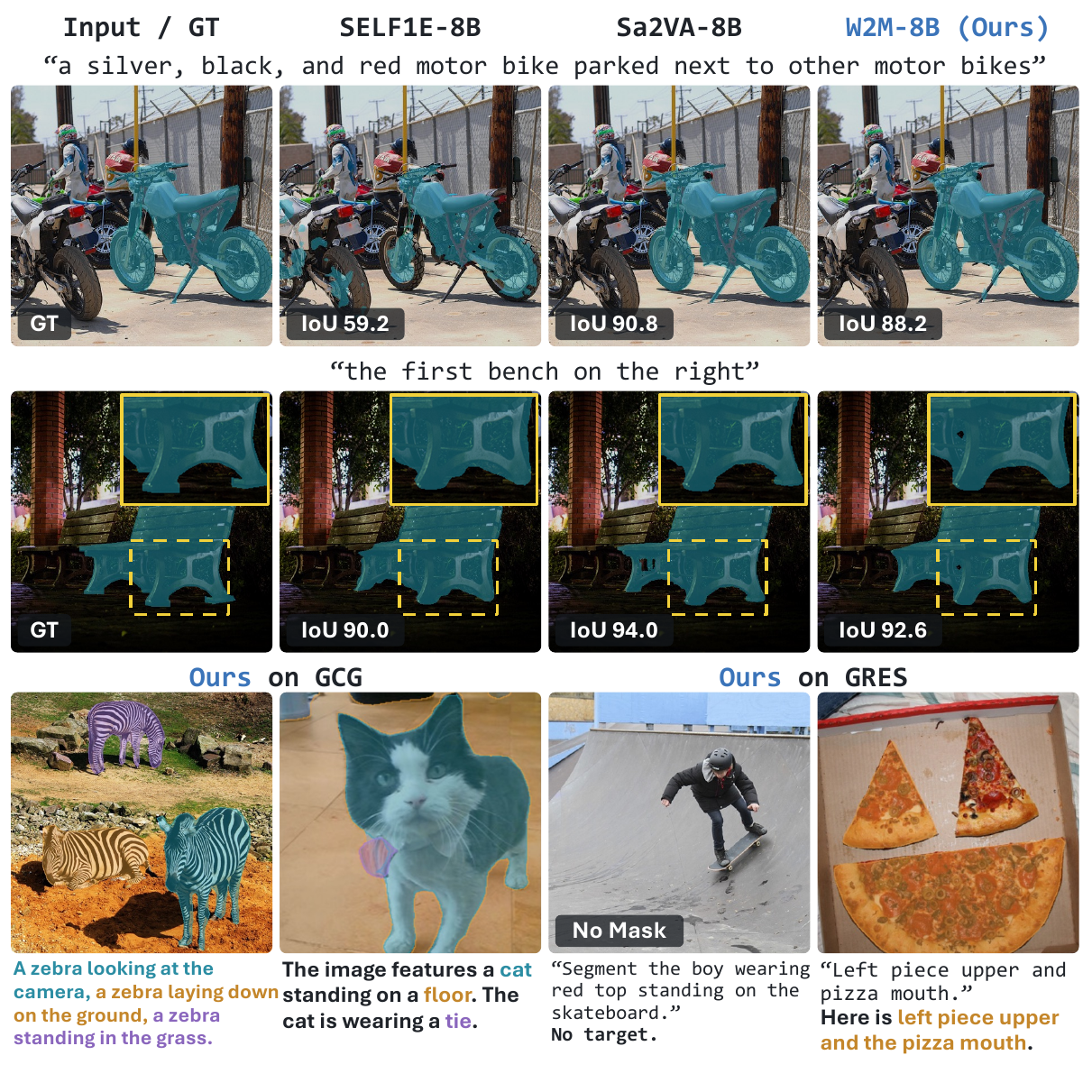}
        \par\nointerlineskip
        \usebox{\wTwoMVisCaptionBox}
        \par\nointerlineskip
        \vfill
        \usebox{\wTwoMReadoutTableBox}
        \par\vspace{0pt}
    \end{minipage}
    \end{nolinenumbers}
\end{table}

\noindent\textbf{Experimental Setup.}
We initialize W2M from pretrained InternVL3~\cite{zhu2025internvl3exploringadvancedtraining} models and jointly train the language backbone with LoRA~\cite{hu2021lora} (rank 256) and the lightweight mask decoder. Our mixed-task training includes RefCOCO/+/g~\cite{yu2016modeling,mao2016generation} and ADE20K~\cite{zhou2019semantic} for referring segmentation; ReasonSeg~\cite{lai2024lisa} for reasoning segmentation; gRefCOCO~\cite{liu2023gres} for generalized referring segmentation; RefCOCO/+/g-MR~\cite{wang2024segllm} for multi-round segmentation; the four GranD-f subsets~\cite{rasheed2024glamm, mao2016generation, yang2022panoptic, plummer2015flickr30k} and GranD-f HA-GCG for grounded conversation generation; plus a 150K subset of LLaVA-665K~\cite{liu2024improved} for visual instruction tuning. Both W2M-2B and W2M-8B are trained for 12,000 steps with a global batch size of 64 (768K samples, $\approx$1.46M mask instances), taking $\approx$20 hours on eight RTX PRO 6000 GPUs. We fix the global random seed to 42 across all experiments. Appendix Sec.~\ref{sec:appendix_details} details the data mix and optimization settings.

\subsection{Main Results}
\label{sec:exp_main}
\noindent\textbf{Referring Expression Segmentation and Efficiency.}
We evaluate W2M on RefCOCO, RefCOCO+, and RefCOCOg~\cite{yu2016modeling,mao2016generation} across expressions with diverse attributes, spatial relations, and complexity. In Table~\ref{tab:res}, using direct prefill readout, W2M-8B achieves the best or second-best performance among specialist-free methods across all splits. On RefCOCO, it obtains 82.8, 84.2, and 80.6\% cIoU on val, testA, and testB, outperforming MLLMSeg-8B~\cite{wang2025unlocking} by up to 1.9 points and SELF1E-8B~\cite{zhang2026rethinking} with nearly $4\times$ fewer added parameters. Compared with SAM2-assisted Sa2VA-8B~\cite{sa2va}, W2M-8B achieves competitive accuracy (within 1.9 average cIoU) while cutting added parameters by 83\% (39.9M vs.\ 238.2M) and latency by 87\% (73.8 vs.\ 577.1 ms), yielding a favorable accuracy--efficiency trade-off without external specialists. Notably, W2M, MLLMSeg~\cite{wang2025unlocking}, and SELF1E~\cite{zhang2026rethinking} use single-pass prefill mode as their interfaces support direct prediction without token generation. For a fairer comparison with generative baselines, we also evaluate W2M-8B autoregressively, where it achieves similar performance while remaining substantially faster at $\approx$150 ms per sample (full generative results and latency breakdowns in Appendix Sec.~\ref{sec:appendix_evaluations}).

\noindent\textbf{General Vision-Language Capabilities.}
We evaluate general multimodal understanding on SEED-Bench, MMStar, MMBench, MMMU, and AI2D~\cite{li2024seedbench,chen2024mmstar,liu2024mmbench,yue2024mmmu,kembhavi2016diagram}. In Table~\ref{tab:vqa}, W2M-2B and W2M-8B closely preserve their InternVL3 backbones, with minimal average relative drops of 2.4\% and 1.3\%. By comparison, existing paradigms incur severe degradation even with much larger VQA training budgets. While we use only a 150K VQA subset, specialist-assisted Sa2VA-8B~\cite{sa2va} drops by 8.9\% despite co-training on the full 665K LLaVA dataset. Specialist-free methods adapting LLM-processed visual states degrade even further, with MLLMSeg-8B~\cite{wang2025unlocking} dropping by 41.7\% and SELF1E-8B~\cite{zhang2026rethinking} by 15.7\% despite using 420K VQA examples. In Sec.~\ref{sec:exp_representation}, controlled ablations show how decoding masks from native visual features helps alleviate competing demands on LLM-processed representations to better retain general vision-language capabilities.

\noindent\textbf{Grounded Conversation Generation.}
We evaluate W2M on grounded conversation generation (GCG)~\cite{rasheed2024glamm}, which requires generating image descriptions with interleaved object phrases and segmentation masks. W2M naturally supports this by decoding masks from the contextualized states of each generated phrase, handling variable target counts while preserving autoregressive generation. In Table~\ref{tab:gcg}, fine-tuned W2M-8B achieves 16.3 METEOR, 49.6 CIDEr, 33.5 AP50, and 46.3 Recall on the test split, outperforming specialist-assisted Sa2VA-8B~\cite{sa2va} by 0.6 CIDEr, 1.3 AP50, and 1.8 Recall points and approaching SAMTok-7B~\cite{zhou2026samtok} without relying on external SAM2 decoders or mask-codebook tokenizers.

\noindent\textbf{Generalized Referring Expression Segmentation.}
We evaluate W2M on gRefCOCO~\cite{liu2023gres}, extending referring segmentation to multiple or absent targets~\cite{luo2025cohd,wu2024see}. W2M handles these cases via contextualized text states, using negative responses to guide empty-mask prediction without a separate no-target head. In Table~\ref{tab:gres}, fine-tuned W2M-8B achieves 85.8\% gIoU, 77.4\% cIoU, and 87.5\% N-acc on validation, outperforming specialist-assisted SAMTok-7B~\cite{zhou2026samtok} by 7.8, 5.3, and 8.0 points, with consistent gains on testA and testB across all metrics.

\noindent\textbf{Qualitative Analysis.}
Fig.~\ref{fig:qualitative} compares W2M-8B against SELF1E-8B~\cite{zhang2026rethinking} and Sa2VA-8B~\cite{sa2va} alongside multi-task examples. On the multi-constraint motorbike query (top), W2M-8B isolates the target without the distractor leakage seen in SELF1E-8B, reflecting the advantage of spatially adaptive text readout over single-token compression. In the bench crops (middle), Sa2VA-8B achieves sharper edges via SAM2, while W2M-8B outperforms SELF1E-8B with smoother boundaries. The bottom row showcases GCG and GRES examples, illustrating interleaved multi-object grounding, multi-target queries, and empty-mask abstention within one unified decoder (more in Appendix Sec.~\ref{sec:appendix_qualitative}). 

\begin{table}[t]
    \centering
    \begin{nolinenumbers}
    \noindent\begin{minipage}{\linewidth}
    \captionsetup{type=table,hypcap=false,font=footnotesize,skip=5pt,position=top}
    \centering
    \caption{Effect of semantic guidance and visual representation selection. We report mean validation cIoU on RefCOCO/+/g and average score across the five VQA benchmarks in Table~\ref{tab:vqa}.}
    \label{tab:representation_ablation}
    \footnotesize
    \setlength{\tabcolsep}{7pt}
    \begin{tabular}{lccc}
        \toprule
        \textbf{Feature} & \textbf{Guidance} & \textbf{cIoU} & \textbf{Avg. VQA ($\boldsymbol{\Delta}$)} \\
        \midrule
        Base   &   -     &   -       & 74.1  \\
        After-LLM    & SEG      & 75.8          & 72.3 ($-1.8$) \\
        After-LLM    & Text & 76.6          & 72.6 ($-1.5$) \\
        Pre-LLM      & SEG      &   76.0        &  72.5  ($-1.6$)   \\
        Pre-LLM      & Text &   77.1        &  72.6  ($-1.5$)   \\
        Native & SEG      & 77.0          & 73.1 ($-1.0$) \\
        \rowcolor[RGB]{232,243,252}
        Native & Text & \textbf{78.2} & \textbf{73.2} ($-0.9$) \\
        \bottomrule
    \end{tabular}
\end{minipage}
\par

    \end{nolinenumbers}
\end{table}
\begin{figure}[t]
    \centering
    \begin{nolinenumbers}
    \captionsetup{hypcap=false}
    \includegraphics[width=\linewidth]{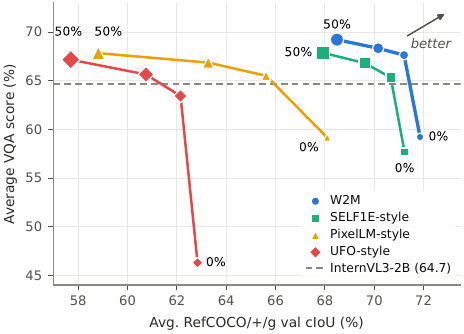}
    \caption{\textbf{Segmentation--VQA trade-off.} Mean cIoU over fixed RefCOCO/+/g validation versus mean VQA accuracy. Along each curve, increasing marker sizes indicate 0, 10, 25, and 50\% VQA data in the training mix.}
    \label{fig:segmentation_vqa_pareto}
    \end{nolinenumbers}
\end{figure}

\subsection{Frozen-Backbone Readout}
\label{sec:exp_frozen}
We next examine how much segmentation-relevant information can be recovered from pretrained MLLM representations without backbone adaptation. From identical InternVL3-8B weights and decoder initialization, we compare three frozen-backbone readouts (all text states, last text state, and mean pooling) alongside W2M with trainable backbone adaptation. All variants share the same decoder and a segmentation-only budget of $\approx$1M mask instances. Frozen variants update only the decoder; adaptation also updates LoRA and visual connector parameters (Appendix Sec.~\ref{sec:appendix_details}).

As shown in Fig.~\ref{fig:frozen}, W2M achieves 70.0\% average cIoU with the entire MLLM frozen, versus 77.5\% with backbone adaptation on the same data (and 80.0\% under the full mixed-task recipe in Table~\ref{tab:res}). Moreover, frozen all-text readout outperforms last-token and mean-pooled conditioning by 5.5 and 4.5 points under identical training conditions. Thus, substantial segmentation information is already accessible in pretrained representations, and the readout interface critically affects how effectively it is recovered.

\subsection{Effect of Text-State Readout}
\label{sec:exp_text}
We test whether spatially adaptive access to multiple contextualized text states provides more effective guidance than compressed or query-independent representations. We compare all-text cross-attention against mean pooling and single-token SEG conditioning (using the final hidden state that predicts the [SEG] token, following~\cite{lai2024lisa,rasheed2024glamm,ren2024pixellm,xia2024gsva}). Since single-vector cross-attention reduces to a spatially uniform bias (Sec.~\ref{sec:text_readout}), we also evaluate two controlled baselines: (1) \textit{SEG Token (FiLM~\cite{perez2018film})}, replacing cross-attention with feature-wise linear modulation for stronger single-state conditioning, and (2) \textit{Query-indep.\ attn.}, aggregating all text states via learned global queries shared across locations to isolate multi-token capacity without spatial adaptivity. All variants share the same InternVL3-8B~\cite{zhu2025internvl3exploringadvancedtraining} initialization, decoder capacity, and 339K-instance RES budget. Beyond the full RefCOCO/+/g validation splits, we evaluate on attribute, single-relation, and multi-constraint subsets built under a blind verification protocol based strictly on images and ground-truth annotations prior to inspecting model predictions (Appendix Sec.~\ref{sec:appendix_details}).

In Table~\ref{tab:text_state_ablation}, spatially adaptive all-text readout achieves the highest overall cIoU of 78.2\%, beating standard SEG conditioning by 1.2 points and mean pooling by 1.6 points. On single-relation queries (Sin. Rela.), single-state SEG variants perform slightly better (67.1\% vs.\ 66.0\%); we conjecture that compressing a simple binary relation into one terminal vector may help suppress the reference-object token, whereas unpooled reference tokens may occasionally attract attention from distractor regions. Conversely, on multi-constraint expressions (Mult. Cons.), single-state conditioning lags by 3.8 points even with FiLM modulation (75.5\% vs.\ 79.3\%), suggesting that single-vector compression still limits access to distributed compositional cues. Query-independent attention reaches 77.8\% on multi-constraint queries; spatially adaptive readout improves this to 79.3\% (+1.5 points), showing the benefits of both token-level capacity and spatial selectivity.

\subsection{Representation Readout and Retention}
\label{sec:exp_representation}
\label{sec:exp_visual}
\noindent\textbf{Visual Representation Selection.}
We evaluate two guidance sources, SEG (single [SEG] state) and Text (all contextualized text states), across three visual representations: After-LLM (final image states), Pre-LLM (connector outputs), and Native (pre-compression ViT features). All six variants share the same InternVL3-8B initialization, decoder, and 339K-instance RES budget. Pre-LLM and After-LLM use 256 tokens ($16\times 16$), while Native retains 1,024 tokens ($32\times 32$) (Appendix Sec.~\ref{sec:appendix_details}).

Table~\ref{tab:representation_ablation} shows that all-text guidance improves cIoU by 0.8 to 1.2 points across all representations. With all-text guidance, Pre-LLM beats After-LLM by 0.5 cIoU points, while Native adds 1.1 cIoU and 0.6 average VQA points, achieving the best result (78.2\% cIoU and 73.2 average VQA, just 0.9 points below the backbone). Thus, native visual decoding improves spatial prediction while better preserving general VQA capabilities, supporting our design of reducing dense-prediction demands on LLM-processed image representations during segmentation adaptation.

\noindent\textbf{Segmentation--Language Trade-off.}
We further compare W2M with three controlled InternVL3-2B implementations: SELF1E-style~\cite{zhang2026rethinking} (SEG--image interactions), UFO-style~\cite{tang2026ufo} (16 mask tokens for token--image decoding), and PixelLM-style~\cite{ren2024pixellm} (six segmentation tokens with a multi-scale decoder). Under a fixed 64K-record budget ($\approx$172K masks at 0\% VQA), we replace 0--50\% of segmentation records with VQA data ($\approx$86K masks at 50\%) to test how each interface balances both tasks (Appendix Sec.~\ref{sec:appendix_details}). In Fig.~\ref{fig:segmentation_vqa_pareto}, W2M consistently outperforms all alternatives across mixtures, achieving 71.21\% cIoU and 67.64\% VQA at 10\% VQA data (vs.\ 70.67\% and 65.33\% for SELF1E-style) and maintaining 68.49\% cIoU and 69.23\% VQA at 50\%, demonstrating a more favorable balance between segmentation accuracy and general vision-language capabilities.\looseness=-1

\section{Conclusion}
\label{sec:conclusion}

We presented Words to Masks (W2M), a lightweight interface for pixel-level grounding via pretrained MLLM representations. By retrieving target cues from contextualized text states using native visual features, W2M predicts masks without external specialists, SEG tokens, or causal attention changes. Frozen-backbone and ablation studies show that spatially adaptive text readout and native visual decoding effectively access the rich spatial information already encoded in pretrained representations. Across benchmarks, W2M delivers strong, efficient segmentation while preserving general VQA capabilities---demonstrating accurate grounding by aligning existing multimodal representations.
\clearpage
\flushbottom
{
    \small
    \bibliographystyle{ieeenat_fullname}
    \bibliography{main}
}

\end{document}